%% file: main.tex
\documentclass[sigconf,nonacm]{acmart}

\usepackage{colortbl}
\usepackage{algorithm}
\usepackage{algorithmic}
\usepackage{tcolorbox}
\tcbuselibrary{skins}

\newtcolorbox{promptbox}[1]{%
  enhanced, sharp corners=all, boxrule=0.7pt,
  colback=black!2, colframe=black!75,
  colbacktitle=black!75, coltitle=white,
  fonttitle=\bfseries,
  left=7pt, right=7pt, top=6pt, bottom=6pt, title={#1}}

\newcommand{\pmstd}[1]{{\small$\pm$#1}}

\begin{document}

\title[AGE: Aggregating Generations as Evidence for Composed Image Retrieval]{AGE: Aggregating Generations as Evidence \\for Composed Image Retrieval}

\author{Yizheng Huang}
\affiliation{%
  \institution{York University}
  \city{Toronto}
  \state{ON}
  \country{Canada}}
\email{hyz@yorku.ca}

\author{Yueting Chen}
\affiliation{%
  \institution{Seattle University}
  \city{Seattle}
  \state{WA}
  \country{USA}}
\email{ychen24@seattleu.edu}

\author{Jimmy X. Huang}
\authornote{Corresponding author.}
\affiliation{%
  \institution{York University}
  \city{Toronto}
  \state{ON}
  \country{Canada}}
\email{jhuang@yorku.ca}

\begin{abstract}
Zero-shot composed image retrieval (ZS-CIR) retrieves a target image from a reference image and modification text without task-specific training. A common training-free pipeline asks a multimodal large language model (MLLM) to generate a target description and then retrieves images by CLIP similarity. This pipeline has two sources of error. A single stochastic description may omit or misinterpret details required by the modification. Global CLIP similarity may also misorder retrieved candidates because it does not directly verify the requested change.
We propose AGE (\emph{Aggregating Generations as Evidence}) for Composed Image Retrieval, a training-free sample-and-aggregate MLLM inference pipeline. AGE treats each MLLM generation as partial evidence rather than a final decision. At the query stage, it samples target descriptions and pools their embeddings to retrieve a candidate set. At the candidate stage, the same MLLM produces repeated relevance grades for small candidate groups. Graded Evidence Aggregation (GEA) accumulates these grades with a bounded Beta pseudo-count representation. Adaptive Challenger Sampling (ACS) directs later assessments toward candidates that could still become top-ranked. AGE then fuses the candidate-stage relevance estimate with query-stage CLIP similarity.
Across four standard ZS-CIR benchmarks, AGE delivers consistently strong retrieval performance, matching or surpassing prior methods while using a single open-source MLLM without task-specific training.
\end{abstract}

\maketitle

\input{sections/introduction}

\input{sections/related_work}

\input{sections/method}

\input{sections/experiments}

\input{sections/statements}

\bibliographystyle{ACM-Reference-Format}
\bibliography{references}

\appendix

\section*{Appendix}

\input{sections/appendix}

\end{document}

%% file: sections/introduction.tex
\section{Introduction}

In composed image retrieval (CIR), a query contains a reference image and modification text. The goal is to retrieve a target image that preserves the relevant reference content and satisfies the requested change \citep{tirg,cirr}. Conventional CIR methods require costly task-specific training. Zero-shot CIR (ZS-CIR) removes this requirement \citep{pic2word,searle_circo}. A training-free ZS-CIR pipeline uses pretrained models without updating their parameters. At the query stage, a multimodal large language model (MLLM) generates a target description. A pretrained vision--language model such as CLIP uses this description to retrieve and rank a candidate set by embedding similarity \citep{cirevl,ldre,osrcir,clip}. At the candidate stage, a conventional pipeline retains the initial CLIP ranking without further assessment.

The above pipeline has two sources of error. At the query stage, a single stochastic MLLM response may omit or misinterpret details required by the modification \citep{ldre}. At the candidate stage, CLIP may misrank candidates because global similarity does not directly verify the requested change \citep{seize,stitch}. For example, an image may contain the correct objects but violate a requested attribute or spatial relation. We address both sources of error with AGE (\emph{Aggregating Generations as Evidence}), a training-free sample-and-aggregate inference pipeline. AGE treats each MLLM generation as partial evidence rather than a final decision. It applies this principle at both stages by pooling sampled target descriptions for retrieval and aggregating repeated MLLM judgments to rank the retrieved candidates.

Specifically, AGE first samples several target descriptions at the query stage. It pools their embeddings into one retrieval query, following prior query ensembling \citep{ldre}. These descriptions serve as \textit{query evidence}. Each may capture a different aspect of the target. Their aggregation supports broad candidate recall. However, query evidence cannot correct errors in the initial CLIP ordering. Even when the target appears in the retrieved candidate set, CLIP may rank a plausible alternative above it without directly checking the requested change. AGE therefore assesses retrieved candidates in small groups with the same MLLM. The MLLM assigns each candidate a relevance grade. A small group provides comparison context without placing the entire candidate set in one prompt. However, a grade may vary across sampled responses or comparison groups \citep{llm_judge,unfair_eval,optionorder}. AGE repeats the assessment with different groups and aggregates the grades as \textit{candidate evidence}.

\begin{figure}[t]
\centering
\includegraphics[width=\columnwidth]{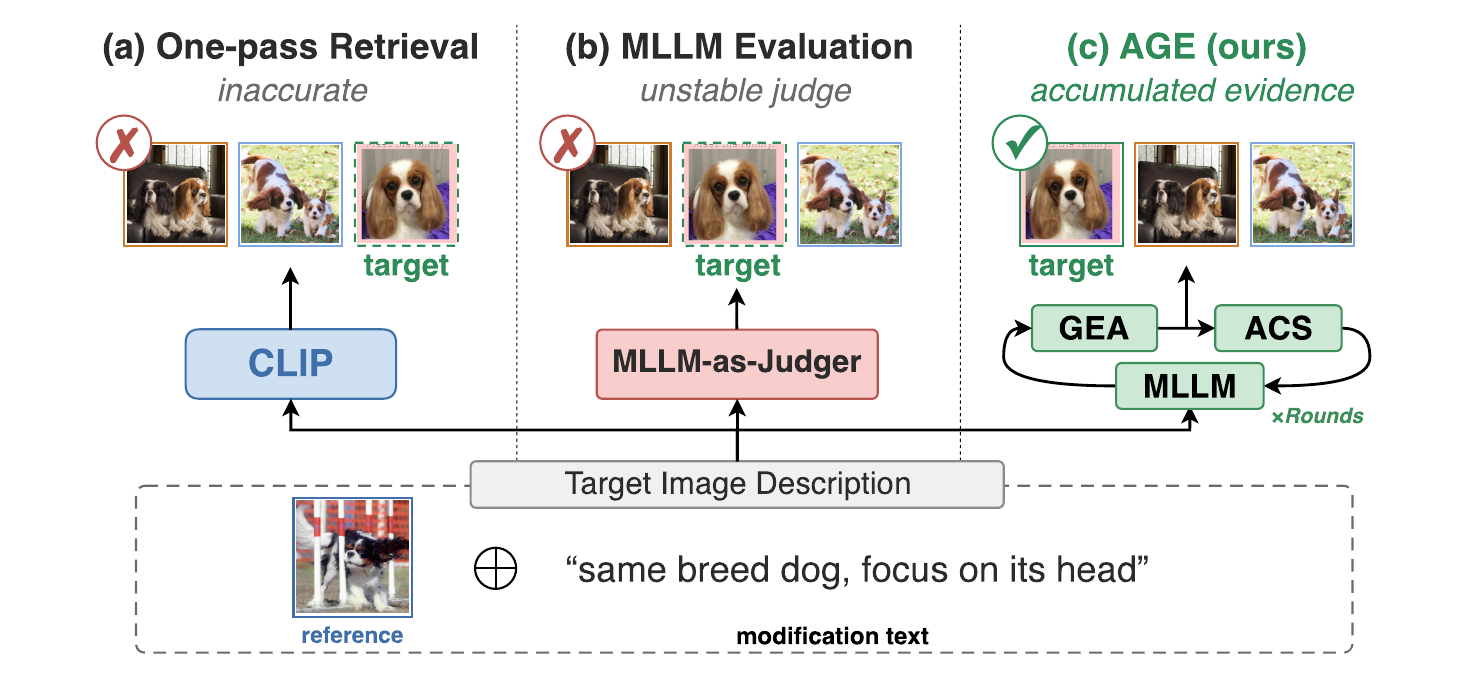}
\caption{Zero-shot CIR as a two-stage inference pipeline. (a) A conventional query stage retrieves with one generated target description. (b) A one-pass candidate stage trusts one MLLM grade. (c) AGE adopts pooled target descriptions for candidate recall, then samples and aggregates graded candidate evidence for the final ranking.}
\label{fig:teaser}
\end{figure}

Figure~\ref{fig:teaser} contrasts AGE with two single-pass alternatives. CLIP-only retrieval provides broad candidate recall but does not directly assess the requested change. A single candidate-stage MLLM judgment performs this assessment but still depends on one response. AGE instead aggregates MLLM generations at both stages and combines candidate evidence with CLIP similarity.

Our contributions are as follows.
\begin{itemize}
\item We present AGE, a two-stage sample-and-aggregate inference pipeline that links pooled query evidence with repeated candidate evidence.
\item We introduce Graded Evidence Aggregation (GEA), a bounded Beta pseudo-count estimator for candidate evidence, and Adaptive Challenger Sampling (ACS), which allocates later samples to unresolved top-ranking decisions.
\item We show that AGE, using one open-source MLLM without task-specific training, achieves the best overall results on CIRCO and GeneCIS and strong performance on CIRR and FashionIQ.
\end{itemize}

%% file: sections/related_work.tex
\section{Related Work}

\textbf{Zero-shot composed image retrieval.} Early CIR methods learn to combine a reference image and modification text from annotated retrieval triplets \citep{tirg,artemis,clip4cir}. ZS-CIR removes this triplet supervision. Training-based approaches instead learn from auxiliary image--caption pairs. They commonly map the reference image to a pseudo-word that is combined with the modification text \citep{pic2word,searle_circo,lincir,contexti2w,predicir}. Training-free approaches use pretrained language or multimodal models at inference time to generate a target description or proxy image, followed by CLIP retrieval \citep{cirevl,ldre,osrcir,seize,cotmr,autocir,ipcir,stitch}. Among these methods, LDRE samples several target descriptions and pools their embeddings to reduce dependence on a single generation \citep{ldre}. This strategy strengthens query construction, but it does not directly assess how well individual retrieved candidates satisfy the requested change.

\textbf{MLLM candidate assessment.} Recent methods use MLLMs to examine retrieved candidates more directly. G-Mixer prunes candidates using attributes extracted from the modification text \citep{gmixer}. WISER follows a retrieve--verify--refine procedure \citep{wiser}. These methods demonstrate the value of candidate-level MLLM assessment, but their final decisions are not built from repeated candidate judgments. This leaves the candidate-stage decision dependent on one response, just as single-description retrieval depends on one query-stage response. AGE connects the two problems: it samples both descriptions and candidate grades, then aggregates each as evidence for retrieval. It does so with a general-purpose MLLM at inference time, without training a task-specific reranker.

Repeated response aggregation has improved the reliability of language-model reasoning through self-consistency \citep{selfconsistency}. This principle is relevant to candidate assessment because language-model judgments can be sensitive to the position and order of presented options \citep{llm_judge,unfair_eval,optionorder}. AGE applies response aggregation at both ZS-CIR stages.

%% file: sections/method.tex
\section{Method}

\begin{figure*}[tbp]
\centering
\includegraphics[width=\textwidth]{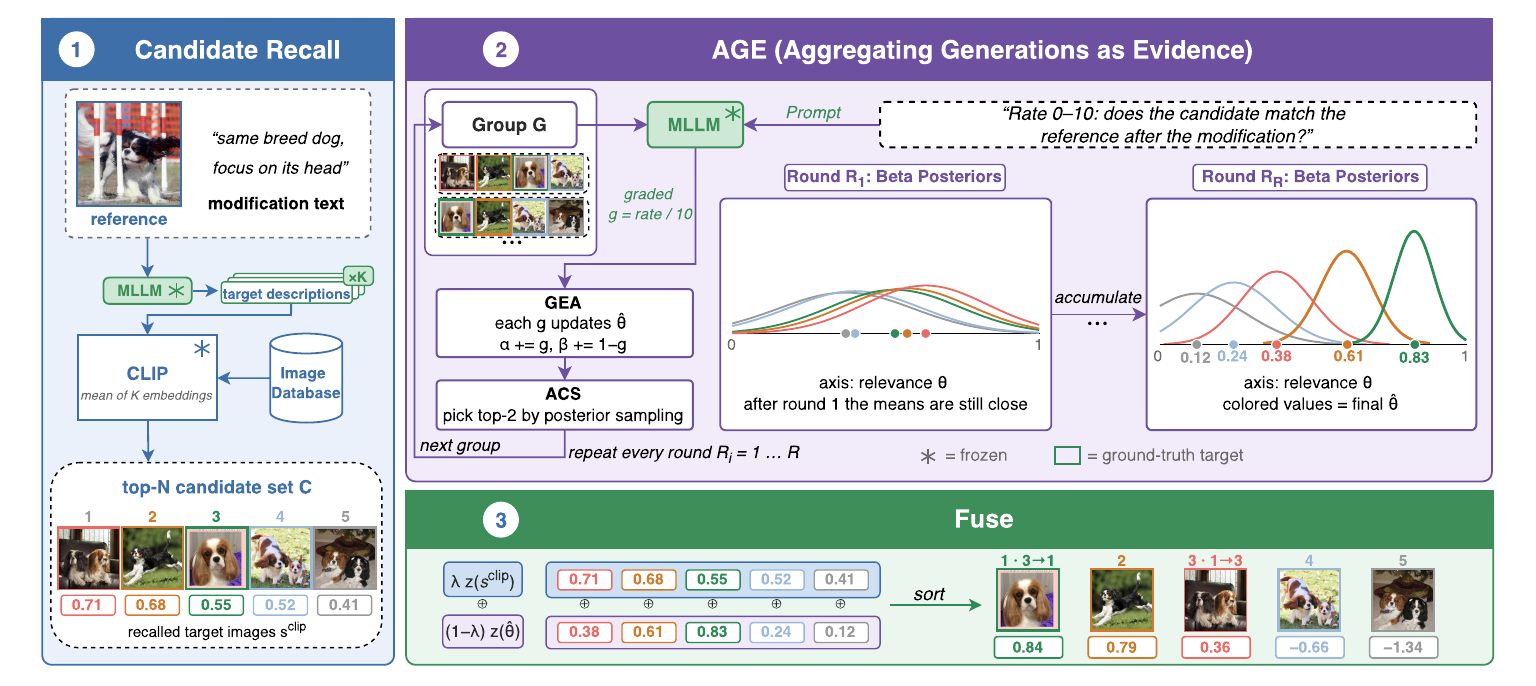}
\caption{Overview of AGE. (1) The query stage uses established target-description ensembling to retrieve a top-$N$ candidate set $\mathcal{C}$. (2) The candidate stage samples relevance grades $g\in[0,1]$ with the same open-source MLLM. GEA aggregates them into per-candidate evidence, and ACS directs later assessments toward candidates that could still become top-ranked. (3) AGE fuses candidate evidence with query-stage similarity to produce the final ranking. Border and curve colors trace the same candidates across panels.}
\label{fig:pipeline}
\end{figure*}

\subsection{Preliminaries}

Formally, a zero-shot composed image retrieval (ZS-CIR) query is $q=(I_r,T_m)$, where $I_r$ is a reference image and $T_m$ describes the requested change. Given an image database $\mathcal{D}=\{I_1,\dots,I_M\}$, the goal is to retrieve the target image $I_t\in\mathcal{D}$ that depicts the reference after the requested change.

A typical training-free ZS-CIR pipeline proceeds in two steps \citep{cirevl,ldre}. First, an MLLM $\mathcal{M}$ generates one target description from the reference image and modification text,
\begin{equation}
\hat T = \mathcal{M}(I_r,T_m).
\label{eq:description}
\end{equation}
Second, the retriever searches the database with this description. We use a shared CLIP embedding space \citep{clip}, with image encoder $\Psi_I$ and text encoder $\Psi_T$, and score each database image $I_i$ by cosine similarity,
\begin{equation}
s^{\mathrm{clip}}_i = \cos\!\big(\Psi_T(\hat T),\, \Psi_I(I_i)\big),
\label{eq:clip}
\end{equation}
The $N$ highest-scoring images form the candidate set,
\begin{equation}
\mathcal{C} = \mathrm{Top}\text{-}N\big(\{s^{\mathrm{clip}}_i\}_{I_i\in\mathcal{D}}\big) = \{c_1,\dots,c_N\} \subseteq \mathcal{D}.
\label{eq:topN}
\end{equation}
The retrieval result is the database ranked in descending order of $s^{\mathrm{clip}}_i$, with $\mathcal{C}$ containing its first $N$ images.

\subsection{AGE Framework}

The conventional pipeline has two sources of error. A single description in Eq.~\ref{eq:description} is one stochastic MLLM response and may omit or misinterpret details needed to satisfy the requested change. The pretrained CLIP similarity in Eq.~\ref{eq:clip} measures global image--text alignment rather than directly verifying the modification, so it may misorder the retrieved candidates. AGE addresses both through one sample-and-aggregate principle: treat each MLLM generation as partial evidence rather than a final answer. We discuss each stage in detail below.

At the query stage, AGE samples $K$ target descriptions $\hat T^{(1)},\dots,\hat T^{(K)}$ and pools their text embeddings as query evidence:
\begin{equation}
\mathbf{e}_q = \frac{1}{K}\sum_{k=1}^{K}\Psi_T\bigl(\hat T^{(k)}\bigr),
\label{eq:query_ensemble}
\end{equation}
AGE uses $\mathbf{e}_q$ in place of $\Psi_T(\hat T)$ in Eq.~\ref{eq:clip} to retrieve the candidate set $\mathcal{C}$, following established description ensembling \citep{ldre}. Pooling several descriptions reduces dependence on any single generation and provides $\mathcal{C}$ for the subsequent candidate-level assessment.

At the candidate stage, AGE uses the same MLLM as a second evidence source alongside CLIP. Given the reference image, modification text, and a candidate image, the MLLM produces a relevance grade indicating how well the candidate preserves the reference while satisfying the requested change.

Formally, let $\hat\theta_i$ denote the candidate-stage relevance estimate for candidate $c_i$. AGE fuses this estimate with the query-stage CLIP similarity $s^{\mathrm{clip}}_i$. AGE standardizes both signals over $\mathcal{C}$ and takes a convex combination:
\begin{equation}
s^{\mathrm{final}}_i = \lambda\, z\!\left(s^{\mathrm{clip}}_i\right) + (1-\lambda)\, z\!\left(\hat\theta_i\right),
\label{eq:fusion}
\end{equation}
Here, $\lambda\in[0,1]$ controls the balance between query-stage similarity and candidate evidence. For each query, $z(\cdot)$ standardizes a signal over $\mathcal{C}$ by subtracting its mean and dividing by its standard deviation. When the signal is constant, AGE maps its standardized values to zero. Figure~\ref{fig:pipeline} summarizes the complete AGE pipeline.

However, obtaining a reliable $\hat\theta_i$ is not trivial. Presenting the full candidate set in one MLLM request holds the comparison context fixed across rounds, while grading each candidate alone removes that context entirely. AGE therefore grades candidates in small groups and aggregates repeated group-conditioned grades with Graded Evidence Aggregation (GEA), detailed next.

\subsection{Graded Evidence Aggregation}

Graded Evidence Aggregation (GEA) constructs candidate evidence by accumulating bounded relevance grades over $R$ grading rounds. In each round, a group $\mathcal{G}$ contains $b=|\mathcal{G}|$ candidates. AGE places the reference image $I_r$, modification text $T_m$, and all $b$ candidate images in one prompt. In a single request, the MLLM acts as a graded judge $\mathcal{J}$ and returns one relevance grade for every $c_i\in\mathcal{G}$:
\begin{equation}
g_i = \mathcal{J}\!\big(I_r,\, T_m,\, c_i \mid \mathcal{G}\big) \in [0,1].
\label{eq:judge}
\end{equation}
The group provides comparison context but shows only part of the candidate set. Changing the group changes this comparison context. Prior work also shows that language-model judgments can be sensitive to position and option order \citep{llm_judge,unfair_eval,optionorder}. AGE evaluates candidates across repeated groups and uses GEA to aggregate the resulting grades.

A larger $g_i$ indicates a closer match to the reference after the requested change. The judge emits an integer from $0$ to $10$, which AGE rescales to $[0,1]$. A running mean summarizes relevance but does not provide the evidence distribution needed for later sample allocation. Accordingly, GEA uses a Beta distribution over the candidate relevance $\theta_i$. Its support matches the grade range $[0,1]$. Its mean estimates relevance, while its concentration reflects the amount of accumulated evidence. GEA initializes $\alpha_i=\beta_i=1$, yielding a uniform distribution with no initial preference.

We interpret $\alpha_i-1$ and $\beta_i-1$ as fractional pseudo-counts of relevance and non-relevance evidence. Each grade contributes $g_i$ to relevance and $1-g_i$ to non-relevance. After $n_i$ grades $g_{i,1},\dots,g_{i,n_i}$, the shape parameters are
\begin{equation}
\alpha_i = 1 + \sum_{j=1}^{n_i} g_{i,j}, \qquad
\beta_i = 1 + \sum_{j=1}^{n_i} \bigl(1 - g_{i,j}\bigr).
\label{eq:counts}
\end{equation}
These shape parameters define the Beta distribution:
\begin{equation}
\theta_i \sim \mathrm{Beta}(\alpha_i,\beta_i).
\label{eq:beta_distribution}
\end{equation}
GEA takes its mean as the candidate-stage relevance estimate:
\begin{equation}
\hat\theta_i = \mathbb{E}[\theta_i] = \frac{\alpha_i}{\alpha_i+\beta_i}.
\label{eq:mean}
\end{equation}
Each group-conditioned grade updates the pseudo-count representation incrementally. Retaining the full grade preserves the distinction between partial and strong matches that binary thresholding would discard.

\subsection{Adaptive Challenger Sampling}

GEA updates the relevance estimate and Beta distribution of each graded candidate after every round. Because candidate grading proceeds over $R$ rounds of $b$ candidates each, these updates can guide the formation of every subsequent group. A uniform policy ignores this evidence and can continue grading candidates that are unlikely to affect the top of the ranking. Adaptive Challenger Sampling (ACS) instead uses the candidates' Beta distributions to prioritize those that could still change the top-ranked result.

ACS focuses grading on the candidates most likely to determine the top-ranked result. When forming each group, it draws possible relevance values from the candidates' Beta distributions to identify the current best candidate, referred to as the \textit{leader}, and its most competitive alternatives, referred to as \textit{challengers}. These draws allow both estimated relevance and the amount of accumulated evidence to guide group formation. As new MLLM grades update the Beta distributions, the leader and challengers may change. Every candidate starts from the same uniform Beta distribution, so ACS selects the group in this way from the first round onward. Candidates that remain ungraded keep that initialization and stay selectable, and their width makes them likely early picks.

ACS applies a rule inspired by top-two sampling to balance the two sides of the top-ranking decision \citep{russo2016,thompson1933}. It first draws one value from each candidate's Beta distribution,
\begin{equation}
\tilde\theta_i \sim \mathrm{Beta}(\alpha_i,\beta_i),
\label{eq:sample}
\end{equation}
and defines the leader as the candidate with the largest draw,
\begin{equation}
i^{(1)} = \operatorname*{arg\,max}_{i}\ \tilde\theta_i.
\label{eq:leader}
\end{equation}
It then draws an independent value $\tilde\theta'_i\sim\mathrm{Beta}(\alpha_i,\beta_i)$ for each candidate and defines the challenger as the non-leader candidate with the largest independent draw,
\begin{equation}
i^{(2)} = \operatorname*{arg\,max}_{i \neq i^{(1)}}\ \tilde\theta'_i.
\label{eq:challenger}
\end{equation}
The independent draw allows a candidate with either high estimated relevance or few accumulated grades to emerge as the challenger.

ACS fills the group one candidate at a time. For each position, it redraws the Beta values and identifies a leader and a challenger. It adds the leader with probability $\rho\in[0,1]$ and the challenger with probability $1-\rho$, skipping candidates already selected for the group. Thus, $\rho$ controls how grading is allocated between reassessing the leader and testing competitive challengers. This process continues until the group contains $b$ distinct candidates.

By concentrating later groups on candidates that could still become top-ranked, ACS aims to make the final ordering more reliable.

%% file: sections/experiments.tex
\section{Experiments}

\begin{table*}[ht]
\centering
\caption{Comparison on the CIRCO and CIRR test sets. $^\dagger$WISER additionally uses a 7B verifier and a diffusion editor. $^\ddagger$IP-CIR is built on LDRE and additionally uses a diffusion generator.}
\label{tab:cirr_circo}
\setlength{\tabcolsep}{2.0pt}
{\small
\begin{tabular}{lclcccccccccc}
\toprule
& & & \multicolumn{4}{c}{CIRCO ($\mathrm{mAP@}k$\,$\uparrow$)} & \multicolumn{3}{c}{CIRR (R@$k$\,$\uparrow$)} & \multicolumn{3}{c}{CIRR (R$_{\mathrm{Sub}}$@$k$\,$\uparrow$)} \\
\cmidrule(lr){4-7}\cmidrule(lr){8-10}\cmidrule(lr){11-13}
Method & TF & Model & $5$ & $10$ & $25$ & $50$ & $1$ & $5$ & $10$ & $1$ & $2$ & $3$ \\
\midrule
LinCIR \citep{lincir}    & $\times$ & --        & 19.71 & 21.01 & 23.13 & 24.18 & 35.25 & 64.72 & 76.05 & 63.35 & 82.22 & 91.98 \\
PrediCIR \citep{predicir}& $\times$ & --        & 23.70 & 24.60 & 25.40 & 26.00 & 37.00 & 66.10 & 77.90 & --    & --    & --    \\
\midrule
\multicolumn{13}{l}{\textit{GPT family}} \\
CIReVL \citep{cirevl}    & \checkmark & GPT-3.5      & 26.77 & 27.59 & 29.96 & 31.03 & 34.65 & 64.29 & 75.06 & 67.95 & 84.87 & 93.21 \\
SEIZE \citep{seize}      & \checkmark & GPT-3.5      & 32.46 & 33.77 & 36.46 & 37.55 & 38.87 & 69.42 & 79.42 & 74.15 & 89.23 & 95.71 \\
LDRE \citep{ldre}        & \checkmark & GPT-3.5      & 31.12 & 32.24 & 34.95 & 36.03 & 36.15 & 66.39 & 77.25 & 68.82 & 85.66 & 93.76 \\
OSrCIR \citep{osrcir}    & \checkmark & GPT-4o       & 30.47 & 31.14 & 35.03 & 36.59 & 37.26 & 67.25 & 77.33 & 69.22 & 85.28 & 93.55 \\
G-Mixer \citep{gmixer}   & \checkmark & GPT-4o       & 31.79 & 32.54 & 35.49 & 36.87 & 39.18 & 69.83 & 79.35 & 72.36 & 87.25 & 93.85 \\
WISER \citep{wiser}      & \checkmark & GPT-4o$^\dagger$ & \underline{36.53} & \underline{38.14} & \underline{40.46} & \underline{41.26} & \textbf{49.54} & \textbf{77.40} & \textbf{85.76} & \textbf{78.10} & 89.06 & 92.68 \\
\midrule
\multicolumn{13}{l}{\textit{Open-source LLM or MLLM}} \\
IP-CIR \citep{ipcir}$^{\ddagger}$ & \checkmark & Qwen1.5-32B & 32.75 & 34.26 & 36.86 & 38.03 & 39.25 & 70.07 & 80.00 & 69.95 & 86.87 & 94.22 \\
CoTMR \citep{cotmr}      & \checkmark & Qwen2-VL-72B & 32.23 & 32.72 & 35.60 & 36.83 & 36.36 & 67.52 & 77.82 & 71.19 & 86.34 & 93.87 \\
STiTch \citep{stitch}    & \checkmark & Qwen2-VL-7B  & 34.40 & 35.56 & 38.07 & 40.02 & 39.23 & 69.95 & 79.56 & 73.56 & \underline{89.50} & \underline{95.86} \\
\rowcolor{gray!12}
AGE (ours)       & \checkmark & Qwen3-VL-4B  & \textbf{40.31}\,\pmstd{0.68} & \textbf{40.84} & \textbf{42.50} & \textbf{43.30} & \underline{48.55}\,\pmstd{0.11} & \underline{75.52} & \underline{83.35} & \underline{77.83} & \textbf{90.75} & \textbf{96.07} \\
\bottomrule
\end{tabular}}
\end{table*}

\begin{table*}[ht]
\centering
\caption{Comparison on the FashionIQ validation set. $^\dagger$WISER additionally uses a 7B verifier and a diffusion editor.}
\label{tab:fashioniq}
\setlength{\tabcolsep}{3.4pt}
{\small
\begin{tabular}{lclcccccccc}
\toprule
& & & \multicolumn{2}{c}{Shirt} & \multicolumn{2}{c}{Dress} & \multicolumn{2}{c}{Toptee} & \multicolumn{2}{c}{Average} \\
\cmidrule(lr){4-5}\cmidrule(lr){6-7}\cmidrule(lr){8-9}\cmidrule(lr){10-11}
Method & TF & Model & R@10 & R@50 & R@10 & R@50 & R@10 & R@50 & R@10\,$\uparrow$ & R@50\,$\uparrow$ \\
\midrule
LinCIR \citep{lincir}  & $\times$ & --        & 46.76 & 65.11 & 38.08 & 60.88 & 50.48 & 71.09 & \underline{45.11} & 65.69 \\
PrediCIR \citep{predicir}& $\times$ & --        & 48.20 & 67.40 & 39.70 & 62.40 & 53.70 & 73.60 & \textbf{47.20} & \textbf{67.80} \\
\midrule
\multicolumn{11}{l}{\textit{GPT family}} \\
CIReVL \citep{cirevl}  & \checkmark & GPT-3.5      & 33.71 & 51.42 & 27.07 & 49.53 & 35.80 & 56.14 & 32.19 & 52.36 \\
SEIZE \citep{seize}    & \checkmark & GPT-3.5      & 43.60 & 65.42 & 39.61 & 61.02 & 45.94 & 71.12 & 43.05 & \underline{65.85} \\
LDRE \citep{ldre}      & \checkmark & GPT-3.5      & 35.94 & 58.58 & 26.11 & 51.12 & 35.42 & 56.67 & 32.49 & 55.46 \\
OSrCIR \citep{osrcir}  & \checkmark & GPT-4o       & 38.65 & 54.71 & 33.02 & 54.78 & 41.04 & 61.83 & 37.57 & 57.11 \\
G-Mixer \citep{gmixer} & \checkmark & GPT-4o       & 39.65 & 59.61 & 34.71 & 58.85 & 44.77 & 67.47 & 39.71 & 61.98 \\
WISER \citep{wiser}    & \checkmark & GPT-4o$^\dagger$ & 45.98 & 61.58 & 38.57 & 58.35 & 49.21 & 66.96 & 44.59 & 62.30 \\
\midrule
\multicolumn{11}{l}{\textit{Open-source MLLM}} \\
CoTMR \citep{cotmr}    & \checkmark & Qwen2-VL-72B & 38.32 & 62.24 & 34.51 & 57.36 & 41.90 & 64.30 & 38.25 & 61.32 \\
STiTch \citep{stitch}  & \checkmark & Qwen2-VL-7B  & 39.48 & 56.59 & 35.04 & 56.74 & 42.86 & 64.95 & 39.12 & 59.43 \\
\rowcolor{gray!12}
AGE (ours)     & \checkmark & Qwen3-VL-4B  & 42.69 & 57.51 & 36.09 & 53.69 & 45.74 & 64.61 & 41.51\,\pmstd{0.32} & 58.60\,\pmstd{0.24} \\
\bottomrule
\end{tabular}}
\end{table*}

\subsection{Datasets and Evaluation Protocols}

We evaluate AGE on four standard zero-shot composed image retrieval benchmarks. CIRR \citep{cirr} and CIRCO \citep{searle_circo} contain object and scene modifications on natural images. FashionIQ \citep{fashioniq} evaluates attribute changes in fashion images. GeneCIS \citep{genecis} evaluates conditional similarity across four object- and attribute-level tasks.

Following prior work, we use each benchmark's standard evaluation depths. CIRCO uses $\mathrm{mAP@}k$, while the other benchmarks use Recall@$k$. CIRR additionally reports recall within six-image subsets. FashionIQ averages results across three clothing categories, and GeneCIS averages across four conditional-similarity tasks.

For the main comparison and ablation study, we report evaluation-server results on the official CIRR and CIRCO test splits, which contain 4{,}148 and 800 queries, respectively. We evaluate FashionIQ on its validation split and GeneCIS under its test conditions, following prior work. Hyperparameter selection and analysis experiments use validation only.

\subsection{Implementation Details}

For all experiments, we instantiate AGE with the FP8 checkpoint of Qwen3-VL-4B \citep{qwen3vl} at both stages and a frozen OpenCLIP ViT-bigG/14 model \citep{openclip}. The MLLM temperature is set to $0.7$. At the query stage, AGE samples $K{=}5$ target descriptions, averages their text embeddings, and retrieves the top $N{=}32$ images to form $\mathcal{C}$. GeneCIS instead provides a closed candidate set of 15 images, which AGE uses in full. All experiments run on one RTX 5080 GPU.

Unless otherwise stated, candidate grading runs for $R{=}20$ rounds with a group size of $b{=}4$, and ACS uses $\rho{=}0.5$. The MLLM generates integer grades from $0$ to $10$, which AGE rescales to $[0,1]$. We set the fusion weight to $\lambda{=}0.4$ for all datasets. Both stages sample from the MLLM, so AGE is stochastic. To quantify its run-to-run variation, we repeat the entire pipeline end to end with three seeds $\{42, 43, 44\}$ and report the sample standard deviation of each headline metric alongside our results. Appendix~\ref{sec:prompts} gives the query-stage and grading prompts in full. Appendices~\ref{sec:ksweep} to \ref{sec:qualitative} further examine the number of pooled target descriptions $K$, the candidate group size $b$, and additional case studies.

\subsection{Main Results}

\begin{table*}[ht]
\centering
\caption{Comparison on the GeneCIS test set (Recall@$k$ per task and Average Recall@1).}
\label{tab:genecis}
\setlength{\tabcolsep}{1.7pt}
{\small
\begin{tabular}{llccccccccccccc}
\toprule
& & \multicolumn{3}{c}{Focus Attribute} & \multicolumn{3}{c}{Change Attribute} & \multicolumn{3}{c}{Focus Object} & \multicolumn{3}{c}{Change Object} & Avg. \\
\cmidrule(lr){3-5}\cmidrule(lr){6-8}\cmidrule(lr){9-11}\cmidrule(lr){12-14}\cmidrule(lr){15-15}
Method & Model & R@1 & R@2 & R@3 & R@1 & R@2 & R@3 & R@1 & R@2 & R@3 & R@1 & R@2 & R@3 & R@1\,$\uparrow$ \\
\midrule
\multicolumn{15}{l}{\textit{GPT family}} \\
CIReVL \citep{cirevl} & GPT-3.5      & 20.9 & 34.4 & 44.9 & 16.5 & 29.0 & 39.8 & 15.1 & 25.6 & 33.4 & 18.5 & 31.6 & 41.4 & 17.8 \\
SEIZE \citep{seize}   & GPT-3.5      & \underline{22.9} & 36.2 & \underline{47.3} & 18.6 & \underline{31.4} & \underline{42.7} & \underline{18.2} & 28.8 & 37.6 & 19.6 & 33.0 & 43.5 & 19.8 \\
OSrCIR \citep{osrcir} & GPT-4o       & 22.7 & \underline{36.4} & 47.0 & 17.9 & 30.8 & 42.0 & 16.9 & 28.4 & 36.7 & \underline{21.0} & \underline{33.4} & \underline{44.2} & 19.6 \\
G-Mixer \citep{gmixer}& GPT-4o       & --   & --   & --   & --   & --   & --   & --   & --   & --   & --   & --   & --   & 20.2 \\
\midrule
\multicolumn{15}{l}{\textit{Open-source MLLM}} \\
STiTch \citep{stitch} & Qwen2-VL-7B  & 21.9 & \underline{36.4} & \textbf{47.9} & \underline{19.6} & \textbf{31.9} & \textbf{42.8} & \textbf{20.2} & \textbf{30.3} & \underline{39.6} & 19.7 & 33.2 & 43.4 & \underline{20.4} \\
\rowcolor{gray!12}
AGE (ours)    & Qwen3-VL-4B  & \textbf{23.6} & \textbf{36.9} & 46.2 & \textbf{19.9} & 29.2 & 38.8 & 16.5 & \underline{29.7} & \textbf{39.8} & \textbf{25.7} & \textbf{39.4} & \textbf{49.0} & \textbf{21.42}\,\pmstd{0.12} \\
\bottomrule
\end{tabular}}
\end{table*}

Tables~\ref{tab:cirr_circo}--\ref{tab:genecis} compare AGE with existing methods on the four benchmarks. The \textbf{TF} column indicates whether a method is training-free, and the \textbf{Model} column lists the LLM or MLLM used when applicable. A dash in the Model column denotes a training-based method that does not use an MLLM. Because AGE is training-free and uses an open-source MLLM, methods in the same group provide the closest comparison, while training-based methods provide broader reference points. We focus on CIRCO $\mathrm{mAP@}5$, CIRR Recall@1, FashionIQ average Recall@10 and Recall@50, and GeneCIS Average Recall@1 as the headline metrics. Values after $\pm$ are the sample standard deviation of AGE across three full-pipeline seeds, baselines are the single-run numbers reported by their authors.

Among the compared methods, AGE achieves the best CIRCO performance at every evaluation depth and ranks second on the CIRR full-set metrics (Table~\ref{tab:cirr_circo}). On CIRCO, AGE reaches $40.31$ $\mathrm{mAP@}5$, improving over WISER by $3.78$ points and surpassing all open-source, proprietary-model, and trained methods in the table. Its consistent lead across all four cutoffs shows that the improvement extends beyond the first few retrieved images. On CIRR, AGE obtains $48.55$ Recall@1, outperforming all trained methods and all other open-source MLLM methods while remaining only $0.99$ points below WISER. AGE also achieves the best RecallSubset@2 and RecallSubset@3. WISER additionally uses a 7B verifier and a diffusion editor, whereas AGE uses the same 4B MLLM at both stages. The subset results show that AGE remains effective when ranking visually similar alternatives.

On FashionIQ, AGE reaches $41.51$ average Recall@10 and ranks third among the training-free methods (Table~\ref{tab:fashioniq}). It exceeds all other open-source MLLM methods at Recall@10, improving over the strongest of them, STiTch, by $2.39$ points. The candidate stage accounts for this result, raising average Recall@10 from $37.32$ to $41.51$. The candidate set contains the target for $52.2\%$ of the queries, which bounds the Recall@10 of any reranking of this set at $52.2$, and AGE reaches about $80\%$ of that bound. On the queries whose target is in the candidate set, the candidate stage raises Recall@10 from $71.22$ to $79.40$. Recall@50 is set by the query stage, since the candidate stage reorders the top $N{=}32$ images.

AGE achieves the best GeneCIS Average Recall@1 among the compared methods, reaching $21.42$ compared with $20.4$ for the open-source STiTch and $20.2$ for the proprietary-model G-Mixer (Table~\ref{tab:genecis}). The largest margin occurs on the change-object task, where AGE reaches $25.7$ Recall@1 and exceeds the strongest baseline by $4.7$ points.

Overall, AGE outperforms the other open-source MLLM methods on the headline top-ranking metric of all four benchmarks. It also achieves the best overall results on CIRCO and GeneCIS, surpassing proprietary-model methods and, where reported, training-based methods. The gains are strongest near the top of the ranking, which aligns with AGE's candidate-stage objective.

\subsection{Component Ablation}
\label{subsec:ablation}

We build AGE incrementally to isolate the contribution of each component on the official CIRCO and CIRR test splits (Table~\ref{tab:ablation}). The query-stage baseline uses $K{=}5$ pooled target descriptions and CLIP similarity without direct candidate assessment. Pointwise grading adds one isolated MLLM grade for each candidate and fuses it with query-stage similarity. With the same $K{=}5$ query, pointwise grading improves CIRCO $\mathrm{mAP@}5$ by $6.65$ points and CIRR Recall@1 by $8.43$ points. This result establishes the benefit of directly assessing the retrieved candidates. All variants share the same MLLM and CLIP model, so these gains do not come from the backbone.

\begin{table}[tbp]
\centering
\caption{Component ablation on the official CIRCO and CIRR test splits. All configurations were fixed on the validation splits before submission to the official test servers. $\Delta$ denotes the gain over the query-stage baseline with $K{=}5$. Rows below the pointwise variants use $K{=}5$ and $80$ grades per query. ``Repeated'' allocates them uniformly, and ``mean'' averages raw grades instead of using the Beta estimate.}
\label{tab:ablation}
\setlength{\tabcolsep}{3.2pt}
{\small
\begin{tabular}{l cc cc}
\toprule
& \multicolumn{2}{c}{CIRCO} & \multicolumn{2}{c}{CIRR} \\
\cmidrule(lr){2-3}\cmidrule(lr){4-5}
Variant & mAP@5 & $\Delta$ & R@1 & $\Delta$ \\
\midrule
Query stage ($K{=}5$)     & 28.46 & --       & 35.52 & --       \\
Pointwise ($K{=}1$)       & 31.79 & $+3.33$  & 42.12 & $+6.60$  \\
Pointwise ($K{=}5$)       & 35.11 & $+6.65$  & 43.95 & $+8.43$  \\
Repeated pointwise, mean & 35.56 & $+7.10$ & 44.00 & $+8.48$ \\
Repeated group, mean & 37.34 & $+8.88$ & 44.36 & $+8.84$ \\
GEA ($K{=}5$)     & 39.94 & $+11.48$ & 47.54 & $+12.02$ \\
GEA + ACS, mean & 39.67 & $+11.21$ & 47.90 & $+12.38$ \\
\rowcolor{gray!12}
GEA + ACS ($K{=}5$) & 40.31 & $+11.85$ & 48.55 & $+13.03$ \\
\bottomrule
\end{tabular}}
\end{table}

The two pointwise variants grade candidates identically and differ only in query construction. Increasing the number of target descriptions from $K{=}1$ to $K{=}5$ adds $3.32$ points on CIRCO and $1.83$ points on CIRR. This controlled comparison supports pooling multiple descriptions as query evidence.

GEA replaces the single isolated grade with repeated group-conditioned grades. Relative to pointwise grading with the same $K{=}5$ query, GEA adds $4.83$ points on CIRCO and $3.59$ points on CIRR, providing the largest additional candidate-stage gain. Two controls with the same $80$ grades per query show where this gain comes from. Averaging repeated isolated grades adds only $0.45$ and $0.05$ points over a single pointwise pass, so repetition alone is not sufficient. Grading in groups of four under the same uniform allocation adds a further $1.78$ and $0.36$ points, so joint assessment is more accurate than independent scoring. GEA contributes the remaining $2.60$ and $3.18$ points. Its Beta distributions also guide allocation: each group takes the $b$ candidates with the largest draws, so earlier grades decide where later grades are spent.

ACS then changes how candidates are selected for later grading rounds and adds a further $0.37$ and $1.01$ points, respectively. On the same grades collected by the full method, the Beta estimate exceeds a direct average by $0.64$ points on CIRCO and $0.65$ points on CIRR. It moves candidates with few grades toward the neutral initialization, so one high grade does not outrank consistent evidence.

\subsection{Parameter Sensitivity}
\label{subsec:sensitivity}

We study two parameters that govern AGE's inference behavior. The number of grading rounds $R$ controls how much candidate evidence is collected, while the fusion weight $\lambda$ balances query-stage similarity and candidate evidence. We vary one parameter at a time on the validation sets.

\begin{figure}[htb]
\centering
\includegraphics[width=\columnwidth]{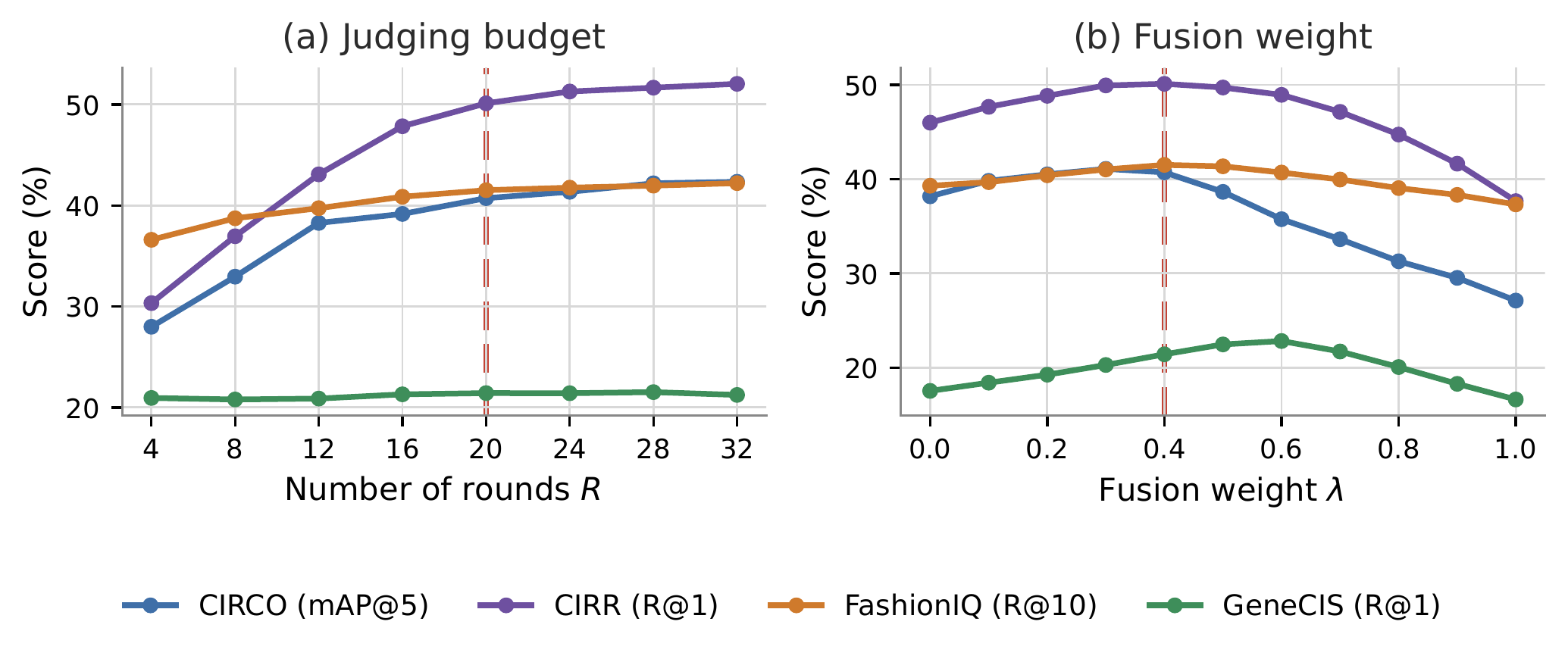}
\caption{Validation sensitivity to (a) candidate-stage grading rounds $R$ and (b) fusion weight $\lambda$ across four benchmarks.}
\label{fig:sensitivity}
\end{figure}

Figure~\ref{fig:sensitivity}(a) shows that increasing $R$ substantially improves CIRCO, CIRR, and FashionIQ before the gains begin to diminish. On CIRCO and CIRR, for example, performance rises from $27.99$ and $30.33$ at $R{=}4$ to $40.72$ and $50.11$ at $R{=}20$. Increasing $R$ further to $32$ yields smaller additional gains of $1.62$ and $1.93$ points, respectively. By this point, repeated grades have stabilized the evidence for candidates near the top, so later rounds contribute less new information to the ranking decision. GeneCIS changes less because its candidate set contains only 15 images, so relatively few rounds already provide broad candidate coverage.

Figure~\ref{fig:sensitivity}(b) shows that every dataset performs best at an intermediate value of $\lambda$. Candidate evidence alone ($\lambda{=}0$) is substantially stronger than query-stage similarity alone ($\lambda{=}1$), showing that direct candidate assessment provides the larger contribution. However, every best-performing setting assigns nonzero weight to query-stage similarity, indicating that the two signals remain complementary.

We further examine the two candidate-stage variants across $R$ to test whether the benefit of adaptive allocation persists beyond the default setting. GEA and ACS use the same number of grades at each matched $R$ (Table~\ref{tab:gea_vs_acs}).

\begin{table}[t]
\centering
\caption{GEA and ACS across candidate-stage rounds $R$ on CIRCO and CIRR validation. $\Delta$ denotes the ACS gain at matched $R$, and the shaded row marks the default setting. Time is the latency of AGE in seconds per query on one RTX 5080.}
\label{tab:gea_vs_acs}
\setlength{\tabcolsep}{2.6pt}
{\small
\begin{tabular}{c cccc cccc}
\toprule
& \multicolumn{4}{c}{CIRCO (mAP@5)} & \multicolumn{4}{c}{CIRR (R@1)} \\
\cmidrule(lr){2-5}\cmidrule(lr){6-9}
$R$ & GEA & ACS & $\Delta$ & Time & GEA & ACS & $\Delta$ & Time \\
\midrule
8  & 32.10 & 32.95 & $+0.85$ & 3.28 & 36.26 & 36.95 & $+0.69$ & 3.24 \\
12 & 35.98 & 38.27 & $+2.29$ & 3.85 & 41.86 & 43.08 & $+1.22$ & 3.79 \\
16 & 38.73 & 39.16 & $+0.43$ & 4.39 & 45.61 & 47.84 & $+2.23$ & 4.32 \\
\rowcolor{gray!12}
20 & 39.59 & 40.72 & $+1.13$ & 4.91 & 48.31 & 50.11 & $+1.80$ & 4.82 \\
24 & 40.10 & 41.35 & $+1.25$ & 5.41 & 49.70 & 51.28 & $+1.58$ & 5.31 \\
28 & 40.64 & 42.19 & $+1.55$ & 5.91 & 50.63 & 51.66 & $+1.03$ & 5.80 \\
32 & 40.97 & 42.34 & $+1.37$ & 6.40 & 51.59 & 52.04 & $+0.45$ & 6.28 \\
\bottomrule
\end{tabular}}
\end{table}

ACS improves GEA at every evaluated $R$, with gains ranging from $0.43$ to $2.29$ points on CIRCO and from $0.45$ to $2.23$ points on CIRR. At the default $R{=}20$, the gains are $1.13$ and $1.80$ points, respectively. The CIRR gain narrows to $0.45$ at $R{=}32$ as additional rounds provide broader candidate coverage. In general, ACS provides a consistent improvement across operating points.

Table~\ref{tab:gea_vs_acs} also reports the time per query at each $R$. AGE issues one query-stage request and $R$ candidate-stage requests, so the time grows linearly with $R$. At the default $R{=}20$, a CIRCO query takes $4.91$\,s in total, whereas the image-editing step of WISER \citep{wiser} alone takes over $30$\,s on the same GPU. The budget is also inexpensive to increase: raising $R$ from $8$ to $20$ collects $2.5$ times as many grades in only $1.5$ times the time.

\subsection{Candidate-Stage MLLM}
\label{subsec:model}

\begin{table}[t]
\centering
\caption{Candidate-stage MLLM at $R{=}20$. CIRCO and CIRR use validation splits here. The shaded row marks the default. }
\label{tab:model}
\setlength{\tabcolsep}{4.0pt}
{\small
\begin{tabular}{l cccc}
\toprule
& CIRCO & CIRR & FashionIQ & GeneCIS \\
MLLM & mAP@5 & R@1 & Avg. R@10 & Avg. R@1 \\
\midrule
\rowcolor{gray!12}
Qwen3-VL-4B & 40.72 & 50.11 & 41.51 & 21.42 \\
Qwen3-VL-8B & 41.33 & 52.24 & 41.79 & 21.33 \\
\midrule
$\Delta$    & $+0.61$ & $+2.13$ & $+0.28$ & $-0.09$ \\
\bottomrule
\end{tabular}}
\end{table}

We replace the candidate-stage MLLM with the larger Qwen3-VL-8B \citep{qwen3vl} and hold the query stage fixed at Qwen3-VL-4B, so both rows of Table~\ref{tab:model} grade identical candidate sets and no hyperparameter is retuned. Both checkpoints are FP8.

The larger grader helps where the metric rewards precision at the top of the ranking, adding $2.13$ Recall@1 on CIRR and $0.61$ mAP@5 on CIRCO against $0.28$ on FashionIQ, while GeneCIS stays within its run-to-run variation. AGE thus transfers to a different grading model without any change to the method. We nonetheless keep Qwen3-VL-4B as the default, and the larger checkpoint is the option to take when that extra cost is affordable.

\subsection{Qualitative Analysis}

\begin{figure}[htb]
\centering
\includegraphics[width=\columnwidth]{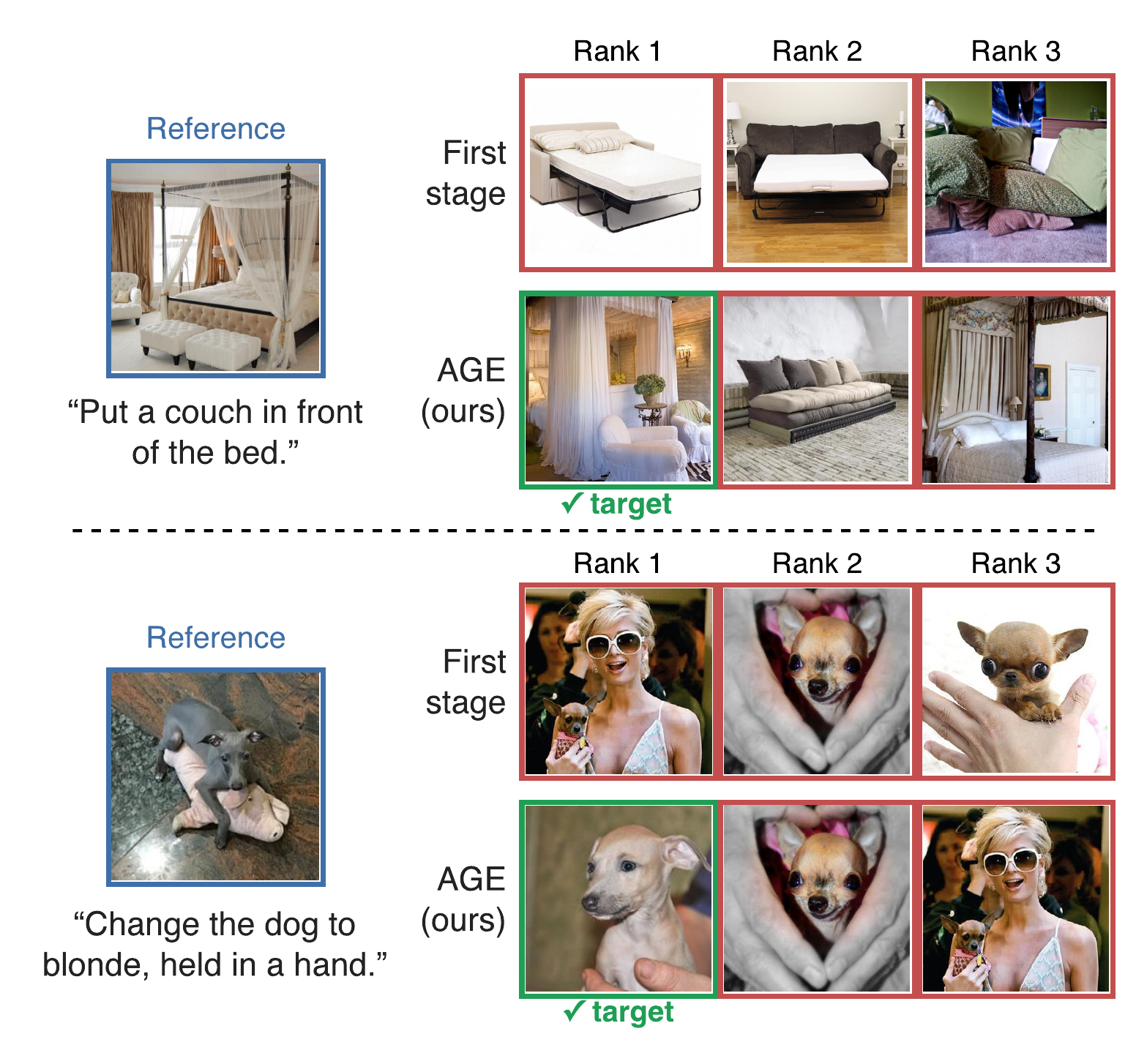}
\caption{CIRR examples comparing the query-stage and final AGE top-three rankings. Green marks the target, and red marks non-target candidates.}
\label{fig:qualitative}
\end{figure}

We qualitatively examine how candidate evidence changes the top of the ranking. Figure~\ref{fig:qualitative} compares the query-stage top three with the final AGE ranking for two CIRR queries. In both examples, the target is retrieved into $\mathcal{C}$ but does not appear among the query-stage top three.

Both examples follow the same pattern: the query-stage top three satisfy individual cues but not their composition, and AGE promotes the target that combines them. The first query asks for a couch in front of the bed, where the query stage returns sofa beds and couches that match the objects but not the requested spatial arrangement. The second asks for a blonde dog held in a hand, where the query-stage results depict a dog or a dog being held but do not combine both cues. In each case, AGE moves the complete composed match to rank one, showing how aggregated candidate grades distinguish it from candidates that satisfy only part of the request.

\section{Conclusion}

We presented AGE, a training-free sample-and-aggregate MLLM inference pipeline for composed image retrieval. AGE treats each MLLM generation as partial evidence at both stages of retrieval. It pools sampled target descriptions into query evidence, aggregates graded relevance responses with GEA, and uses ACS to direct later candidate assessments toward candidates that could still become top-ranked. Experiments across four standard benchmarks demonstrate that aggregating query and candidate evidence produces strong retrieval performance. Future work can combine the candidate stage with stronger retrievers and specialized rerankers and apply it to benchmarks that test finer visual detail.

%% file: sections/statements.tex
\section*{AI Disclosure Statement}

We used generative AI tools to help draft and revise the manuscript text and to prepare tables.

%% file: sections/appendix.tex
This appendix provides additional implementation details for AGE and presents full results for experiments summarized but not tabulated in the main text. Section~\ref{sec:algorithm} gives self-contained pseudocode for the candidate stage, covering the Graded Evidence Aggregation (GEA) updates and the Adaptive Challenger Sampling (ACS) steps that the main text describes in prose. Section~\ref{sec:prompts} reproduces both prompts in full, so that every number reported here and in the main text can be traced to the exact text sent to the multimodal large language model (MLLM). Sections~\ref{sec:ksweep} and \ref{sec:bsweep} report sensitivity to the number of pooled target descriptions $K$ and the candidate group size $b$. Section~\ref{sec:qualitative} adds five qualitative queries at ten ranks each, including a query with several annotated targets and a query with a closed candidate set. Notation, metrics, and the default configuration follow the main text throughout, and every setting is the default unless stated otherwise.

\section{Candidate-Stage Algorithm}
\label{sec:algorithm}

Algorithm~\ref{alg:age} gives self-contained pseudocode for AGE's candidate stage. The query stage hands over two things: the candidate set $\mathcal{C}=\{c_1,\dots,c_N\}$, of default size $N{=}32$, and the query-stage CLIP similarities $\{s^{\mathrm{clip}}_i\}$. The candidate stage reorders these $N$ images.

One round is one MLLM request. AGE places the reference image, the modification text, and the $b$ candidate images of the current group into a single prompt (Section~\ref{sec:prompts}), and the MLLM answers with one integer per candidate in one JSON object. AGE rescales those integers to relevance grades $g_i\in[0,1]$, and GEA adds $g_i$ to $\alpha_i$ and $1-g_i$ to $\beta_i$. Nothing else carries over between rounds: the shape parameters $\alpha_i$ and $\beta_i$ are the method's entire memory of what the MLLM has said, and no grade is revised or discarded once accumulated.

The Beta distribution serves allocation. Its mean summarizes the grades, and its concentration follows the number of grades, not their agreement: the grades $\{0,1\}$ and $\{0.5,0.5\}$ give the same distribution. This suits a fixed budget. As an ambiguous candidate accumulates grades, its distribution narrows around a middling mean, ACS draws it less often, and the remaining rounds go to candidates that can still reach the top.

\begin{figure*}[t]
\begin{promptbox}{Query-stage prompt (OSrCIR, unmodified)}
\small\ttfamily\raggedright
You are an image description expert. You are given a reference image and manipulation text. Your goal is to generate a target image description that reflects the changes described based on manipulation intents while retaining as much image content from the reference image as possible. You should carefully generate an image description of the target image with a thought of your understanding of the manipulation intents.

\medskip
\textbf{Guidelines on generating the Original Image Description.} Ensure that the original image description is thorough and detailed, capturing all visible objects, attributes, and elements. Specific attention should be given to any objects breeds, relationships, color, scenes, and the overarching domain of the image to provide a complete understanding. The original image description should be as accurate as possible, reflecting the content and context of the image.

\medskip
\textbf{Guidelines on generating the Thoughts.} In your Thoughts, explain your understanding of the manipulation intents and how you formulated the target image description. Provide insight into how you interpreted the manipulation intent detailed in the manipulation text, considering various semantic aspects. Conclude with how these understandings were utilized to formulate the target image description, ensuring a logical and visually coherent transformation.

\medskip
\textbf{Guidelines on generating the Reflections.} In your Reflections, summarize how the manipulation intent influenced your approach to transforming the original image description. Explain how the changes made reflect the specific semantic aspects involved, such as addition, negation, spatial relations, or viewpoint. Highlight key decisions that were made to preserve the coherence and context of the original image while meeting the manipulation intent. Reflect on the impact these changes have on the overall appearance or narrative of the image.

\medskip
\textbf{Guidelines on generating the Target Image Description.} The target image description you generate should be complete and can cover various semantic aspects, such as cardinality, addition, negation, direct addressing, compare \& change, comparative, conjunction, spatial relations \& background, viewpoint. The target image description only contains the target image content and needs to be as simple as possible. Minimize aesthetic descriptions as much as possible. Each time generate one target image description only. Keep the target image description as short as possible.

\medskip
\textbf{Guidelines on determining the response.} Respond with exactly the following JSON format and nothing else: \{"Original Image Description": \dots, "Thoughts": \dots, "Reflections": \dots, "Target Image Description": \dots\}
\end{promptbox}
\end{figure*}

\begin{algorithm}[t]
\caption{The AGE candidate stage for one query: GEA accumulates relevance grades and ACS selects each group. Here $z(\cdot)$ standardizes a signal over $\mathcal{C}$ to zero mean and unit standard deviation.}
\label{alg:age}
\raggedright\textbf{Input}: query $(I_r,T_m)$; candidate set $\mathcal{C}=\{c_1,\dots,c_N\}$; query-stage CLIP similarities $\{s^{\mathrm{clip}}_i\}$; grading rounds $R$; group size $b$; leader probability $\rho$; fusion weight $\lambda$\\
\textbf{Output}: candidate-stage ordering of $\mathcal{C}$\par
\begin{algorithmic}[1]
\STATE $\alpha_i \gets 1,\ \beta_i \gets 1$ for every $c_i \in \mathcal{C}$
\FOR{$r = 1$ to $R$}
  \STATE $\mathcal{G} \gets \emptyset$
  \WHILE{$|\mathcal{G}| < b$}
    \STATE draw $\tilde\theta_i\sim\mathrm{Beta}(\alpha_i,\beta_i)$ for all $i$; $i^{(1)}\gets\arg\max_i\tilde\theta_i$
    \STATE draw independent $\tilde\theta'_i\sim\mathrm{Beta}(\alpha_i,\beta_i)$; $i^{(2)}\gets\arg\max_{i\ne i^{(1)}}\tilde\theta'_i$
    \STATE $j\gets i^{(1)}$ with probability $\rho$, otherwise $j\gets i^{(2)}$
    \STATE \textbf{if} $j\notin\mathcal{G}$ \textbf{then} $\mathcal{G}\gets\mathcal{G}\cup\{j\}$
  \ENDWHILE
  \STATE query the graded judge $\mathcal{J}$ once with $(I_r,T_m,\mathcal{G})$ and receive a relevance grade $g_i\in[0,1]$ for every $c_i\in\mathcal{G}$
  \FOR{$i\in\mathcal{G}$}
    \STATE $\alpha_i\gets\alpha_i+g_i$; $\beta_i\gets\beta_i+(1-g_i)$
  \ENDFOR
\ENDFOR
\STATE $\hat\theta_i\gets\alpha_i/(\alpha_i+\beta_i)$ for every $c_i\in\mathcal{C}$
\STATE $s_i^{\mathrm{final}}\gets\lambda z(s_i^{\mathrm{clip}})+(1-\lambda)z(\hat\theta_i)$
\STATE \textbf{return} $\mathcal{C}$ sorted by $s_i^{\mathrm{final}}$ in descending order
\end{algorithmic}
\end{algorithm}

Every candidate starts from the same $\mathrm{Beta}(1,1)$ initialization, so ACS selects every group from the first round onward. Candidates that ACS has not yet reached keep that initialization, whose width makes them likely early picks.

ACS fills the group one position at a time. For each position it draws a leader and a challenger from the current Beta distributions and keeps one of the two, the leader with probability $\rho$. A candidate already placed in the group is discarded and the position redrawn, so every group holds $b$ distinct candidates even though consecutive rounds may hold nearly the same ones. How many grades a candidate receives is an outcome of the allocation and not a fixed quota, so the $Rb$ grades end up spread unevenly over $\mathcal{C}$ by design. Within the prompt, candidates appear in the order in which ACS selects them. Shuffling this order in every round changes validation performance by only $0.31$ $\mathrm{mAP@}5$ on CIRCO and $0.45$ Recall@1 on CIRR, so AGE does not depend on a particular candidate order.

After the last round, GEA turns the accumulated evidence into the candidate-stage relevance estimate $\hat\theta_i$, which AGE fuses with query-stage CLIP similarity. Candidates that ACS never selected were never graded, so they keep their $\mathrm{Beta}(1,1)$ initialization and share the same $\hat\theta_i=0.5$. They are tied in the candidate-stage signal, and their order relative to one another falls to the query-stage term. One query costs $R$ MLLM requests and $Rb$ relevance grades, independently of $N$.

\begin{figure*}[t]
\begin{promptbox}{Candidate-stage grading prompt (ours)}
\small\ttfamily\raggedright
You are an expert image retrieval judge. You will see a reference image, a modification instruction, and several candidate images labeled Candidate 1, Candidate 2, and so on.

\medskip
The correct target image is what the reference image would look like after applying the modification instruction. It must satisfy the instruction while keeping the scene context implied by the reference.

\medskip
Score every candidate independently on a 0-10 integer scale:
10: clearly the reference scene after the requested modification; instruction fully satisfied.
7-9: instruction satisfied, minor mismatch in scene or details.
4-6: partially satisfies the instruction, or right content but wrong context.
1-3: related content but the instruction is not satisfied.
0: unrelated to both the reference and the instruction.

\medskip
Compare the candidates against each other before deciding the scores; use the full scale and avoid giving identical scores unless candidates are truly equally good.

\medskip
Answer with only a JSON object mapping each candidate number to its integer score, for example: \{"1": 7, "2": 0, "3": 4, "4": 9\}. No other text.
\end{promptbox}
\end{figure*}

\section{Prompts}
\label{sec:prompts}

AGE uses two prompts, one per stage. Both are reproduced in full in this section, and neither is tuned per dataset: the same two prompts run on all four benchmarks.

\subsection{Query-Stage Prompt}

The query-stage prompt is the reflective target-description prompt of OSrCIR \citep{osrcir}, which we adopt without modification. It asks the MLLM to describe the reference image, reason about the modification intent, and emit a target description in a fixed JSON schema. The instruction body is reproduced in the box titled \emph{Query-stage prompt}.

\subsection{Candidate-Stage Prompt}

The candidate-stage prompt is the one component of AGE's prompting that is specific to this work. It presents the reference image, the modification text, and a group of $b$ index-labeled candidate images, and asks for one integer grade per candidate in a single JSON object. Requesting all $b$ grades in one response is what makes each grade group-conditioned: the MLLM compares the candidates against one another before committing to a grade.

Prompt design is not a variable in the comparisons that follow. The differences reported in the rest of this appendix and in the main text come from how AGE samples and aggregates responses, not from how it asks for them.

\section{Number of Pooled Target Descriptions}
\label{sec:ksweep}

\begin{table}[ht]
\centering
\caption{Sensitivity to the number of pooled target descriptions $K$ on the four analysis splits: CIRCO, CIRR, and FashionIQ validation, and the released GeneCIS test conditions. All other settings follow the default configuration, the shaded row marks the default $K{=}5$, and $\Delta$ is the change from $K{=}1$ to $K{=}5$.}
\label{tab:ksweep}
\setlength{\tabcolsep}{4.0pt}
{\small
\begin{tabular}{c cccc}
\toprule
& CIRCO & CIRR & FashionIQ & GeneCIS \\
$K$ & mAP@5 & R@1 & Avg. R@10 & Avg. R@1 \\
\midrule
1 & 38.60 & 49.03 & 39.77 & 21.43 \\
2 & 39.29 & 49.10 & 40.48 & 21.23 \\
3 & 39.10 & 49.63 & 41.04 & 21.31 \\
4 & 40.71 & 49.89 & 41.37 & 21.59 \\
\rowcolor{gray!12}
5 & 40.72 & 50.11 & 41.51 & 21.42 \\
\midrule
$\Delta$ & $+2.12$ & $+1.08$ & $+1.74$ & $-0.01$ \\
\bottomrule
\end{tabular}}
\end{table}

Pooling $K$ target descriptions is what keeps the query stage from depending on a single generation. This sweep measures how much accuracy that buys and whether it plateaus. We vary $K$ from $1$ to $5$ while holding every other setting at its default (Table~\ref{tab:ksweep}). Each smaller $K$ pools the first $K$ of the same five sampled descriptions, so the comparison isolates how many descriptions are pooled, not which ones were drawn.

Pooling more descriptions helps the three benchmarks that retrieve from an open image database. CIRCO gains $2.12$ mAP@5, FashionIQ gains $1.74$ average Recall@10, and CIRR gains $1.08$ Recall@1 over the range, in decelerating steps that approach a plateau at $K{=}5$. The effect is largest on CIRCO and FashionIQ, whose metrics reward the quality of the candidate set that the query stage produces. GeneCIS is unaffected, fluctuating within $0.36$ points between its best and worst $K$ without a trend: it supplies a closed candidate set of 15 images per query, so pooling more descriptions can only reorder images that are already available.

Set against the candidate-stage gains reported in the main text these are modest, consistent with pooling as a secondary source of improvement. We use $K{=}5$ because it is the best setting on three of the four benchmarks and neutral on the fourth.

\begin{table}[ht]
\centering
\caption{Sensitivity to the group size $b$ across grading rounds $R$ on CIRCO validation (mAP@5). At $b{=}32$ every round grades the whole candidate set, which leaves ACS nothing to select and reduces the candidate stage to repeated uniform grading. The shaded row marks the default $b{=}4$, and $R{=}20$ is the default operating point.}
\label{tab:bsweep}
\setlength{\tabcolsep}{4.0pt}
{\small
\begin{tabular}{l cccccc}
\toprule
$b$ & $R{=}4$ & $8$ & $12$ & $16$ & $20$ & $24$ \\
\midrule
2              & 23.48 & 24.86 & 27.67 & 29.68 & 31.25 & 33.90 \\
\rowcolor{gray!12}
4              & 27.99 & 32.95 & 38.27 & 39.16 & 40.72 & 41.35 \\
6              & 33.27 & 36.61 & 39.48 & 40.44 & 40.93 & 40.91 \\
8              & 34.07 & 38.29 & 39.75 & 40.27 & 40.55 & 40.49 \\
10             & 34.04 & 38.29 & 40.53 & 40.53 & 40.98 & 40.81 \\
32 (grade all) & 38.57 & 39.46 & 40.33 & 40.31 & 40.72 & 40.83 \\
\bottomrule
\end{tabular}}
\end{table}

\begin{figure*}[htb]
\centering
\includegraphics[width=0.95\textwidth]{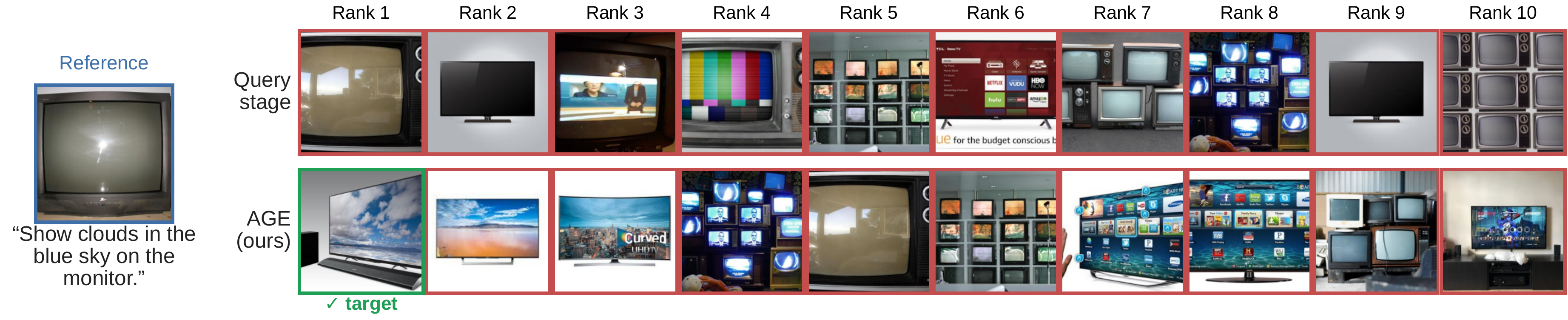}
\caption{A change of screen content on CIRR. Every query-stage result shows a television or monitor, but none of the screens shows clouds in a blue sky. Green marks the target, and red marks non-target candidates.}
\label{fig:qual_s1}
\end{figure*}

\begin{figure*}[htb]
\centering
\includegraphics[width=0.95\textwidth]{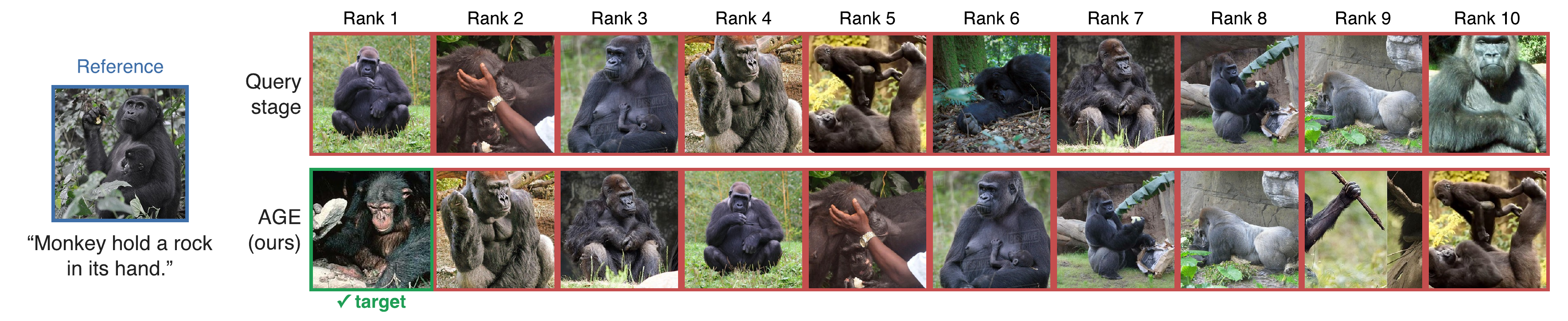}
\caption{An object paired with an action on CIRR. Every query-stage result shows the right animal, but none of them shows it holding a rock.}
\label{fig:qual_s2}
\end{figure*}

\section{Candidate Group Size}
\label{sec:bsweep}

The group size $b$ sets how many candidates the MLLM grades in one request. It raises two questions: whether the candidate stage could grade the whole candidate set in one prompt, and how a fixed grading budget should be divided between group size and rounds.

Table~\ref{tab:bsweep} varies $b$ against the number of rounds $R$ on CIRCO validation. The two are independent, so one query receives $b\times R$ grades. Runtime follows the number of images the MLLM reads, which is $(b{+}1)R$ because every request also contains the reference image. We sweep on CIRCO because its validation split contains 220 queries, which makes a full sweep affordable, and we then apply the selected $b{=}4$ unchanged to the other three benchmarks.

At the default $R{=}20$, only one setting fails. With $b{=}2$ the candidate stage reaches $31.25$ mAP@5, which is $9.47$ points below $b{=}4$: forty grades spread over thirty-two candidates leave the Beta distributions too weak to order them. That row is still climbing at $R{=}24$ and never catches the others.

Every larger group sits on a wide plateau. From $b{=}4$ onward each setting is within $0.3$ points of $b{=}4$, comparable to the run-to-run variation of $\pm0.68$ mAP@5 we report for CIRCO. Grading the entire candidate set in every round ($b{=}32$) reaches $40.72$, matching $b{=}4$ while taking $8.4$ times as long in the candidate stage. Small groups therefore reach the accuracy of full-set grading at a fraction of its runtime.

The $R$ axis shows why larger groups look attractive early and then stop paying off. At $R{=}4$ a large group is far ahead, because it is the only way to cover the candidate set at all: $b{=}32$ reaches $38.57$ where $b{=}4$ reaches $27.99$. That advantage erodes as rounds accumulate. By $R{=}24$ the ordering has reversed, and $b{=}4$ is the best setting in the table at $41.35$.

Matching the number of grades makes the trade-off explicit. At $96$ grades per query, $b{=}4$ with $R{=}24$ reaches $41.35$, ahead of $b{=}6$ with $R{=}16$ at $40.44$ and $b{=}8$ with $R{=}12$ at $39.75$. At $80$ grades, $b{=}4$ with $R{=}20$ reaches $40.72$ against $38.29$ for $b{=}10$ with $R{=}8$. A fixed budget is converted more effectively by smaller groups, because each group is then selected from evidence that has been updated more often.

We keep $b{=}4$ because it sits at the knee of the curve: it is the smallest group size that saturates accuracy, it is the strongest setting at a matched grading budget, and it leaves the most rounds for ACS to allocate.

\begin{figure*}[htb]
\centering
\includegraphics[width=0.95\textwidth]{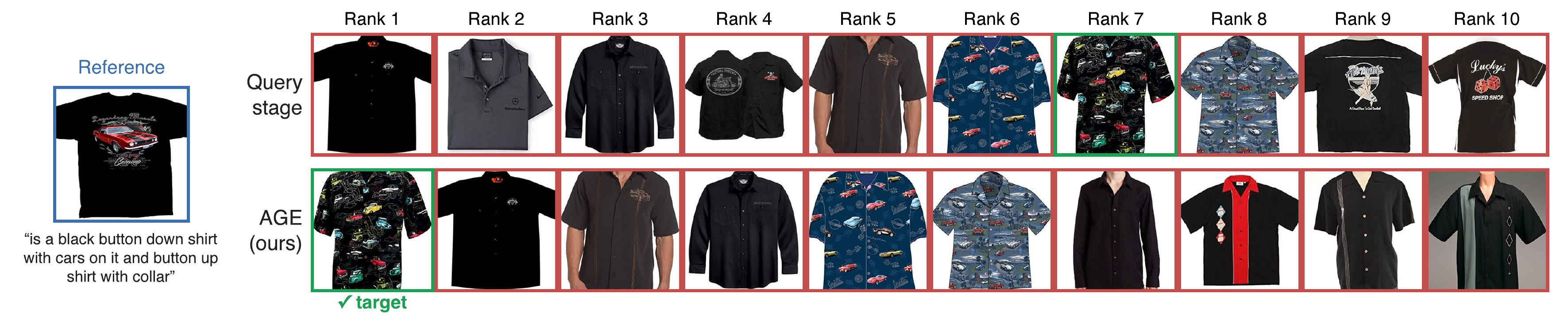}
\caption{A conjunction of requirements on FashionIQ. The query-stage results satisfy one clause each, returning either plain black button-down shirts or car-print shirts in the wrong color, and the target satisfies all three.}
\label{fig:qual_s3}
\end{figure*}

\begin{figure*}[t]
\centering
\includegraphics[width=0.95\textwidth]{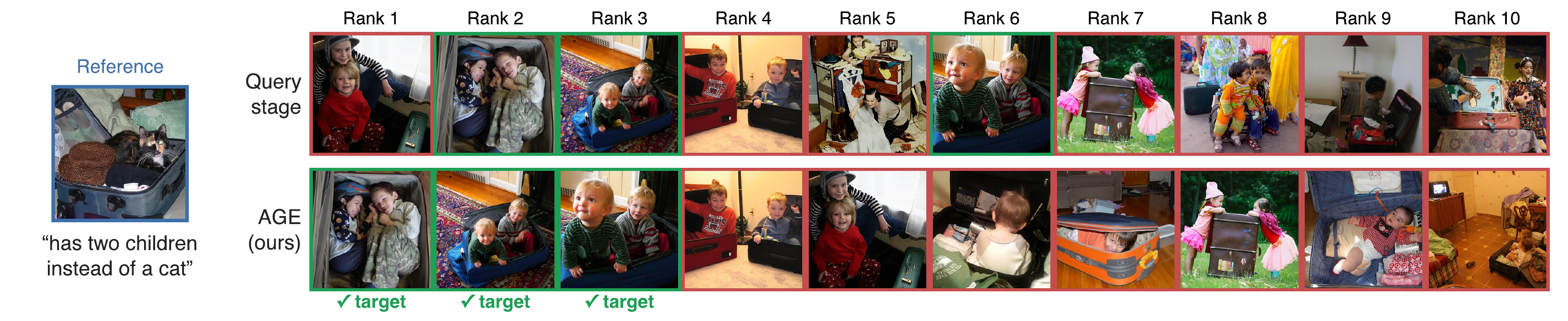}
\caption{A CIRCO validation query with three annotated targets, all marked green. The query stage ranks them second, third, and sixth, giving $\mathrm{AP@}5$ of $0.39$; AGE moves all three into the top three positions, giving $\mathrm{AP@}5$ of $1.00$.}
\label{fig:qual_s4}
\end{figure*}

\begin{figure*}[t]
\centering
\includegraphics[width=0.95\textwidth]{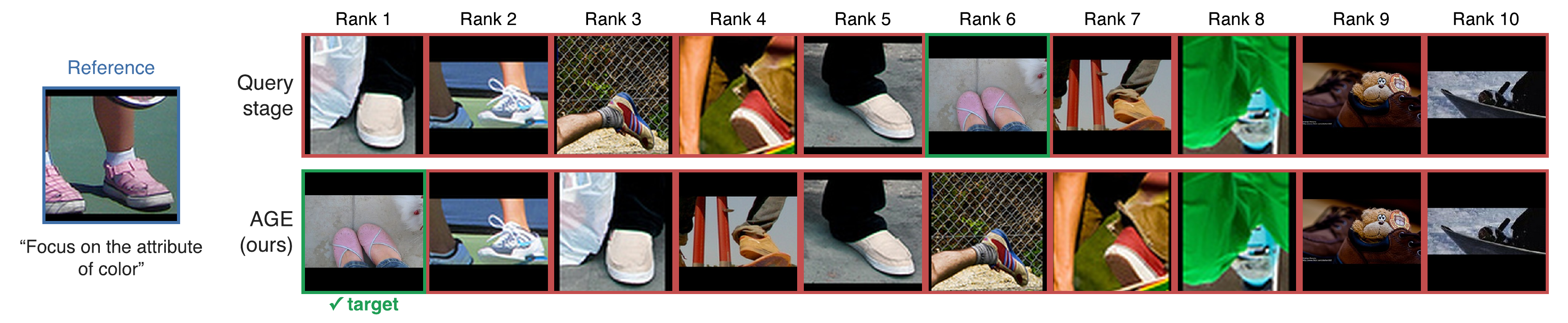}
\caption{A GeneCIS focus-attribute query, showing the top ten of its closed candidate set. The condition names only the attribute to compare; the reference shoe is pink and one candidate is pink. The query stage ranks it sixth and AGE ranks it first.}
\label{fig:qual_s5}
\end{figure*}

\section{Additional Qualitative Examples}
\label{sec:qualitative}

The main text compares the query-stage and AGE top three for two CIRR queries. Figures~\ref{fig:qual_s1}--\ref{fig:qual_s5} add five queries and show ten ranks of each. The extra depth exposes what the candidate stage changes below rank three. Every figure follows the color convention of the main text: green marks an annotated target and red marks a non-target candidate.

In the first three queries the difficulty lies in the modification rather than in the reference. AGE moves the target to rank one in all three. The query stage ranks it twelfth and twenty-second in the two CIRR queries, so it does not appear in the query-stage row at all, and seventh in the FashionIQ query.

Figure~\ref{fig:qual_s1} asks for clouds in a blue sky on the monitor. Every query-stage result is a television or monitor, so the ranking reproduces the object in the reference but misses the requested screen content. AGE places the target first, followed by two monitors with sky scenes that the query stage ranked outside its top ten. Figure~\ref{fig:qual_s2} asks for a monkey holding a rock in its hand. Every query-stage result shows the right animal, so the object clause is satisfied throughout, but none shows a rock being held, and that clause is what separates the target from the rest. Figure~\ref{fig:qual_s3} asks for a black button-down shirt with cars on it. Its requirements are conjunctive, and the query-stage results satisfy them one at a time: the first five are plain black button-down shirts with no cars, and the car-print shirts that follow are blue rather than black. Only the target meets all three at once.

Ten ranks also make the extent of the correction visible. The candidate stage does not discard the query-stage ordering. It largely preserves it and shifts it down: in Figure~\ref{fig:qual_s2} the query-stage top three become ranks four, five, and six. What changes is which candidates reach the top. The candidate stage promotes candidates the query stage ranked well below, moving its ranks four and seven to two and three in that same figure, and it pulls in candidates from outside the query-stage top ten, at ranks two and three in Figure~\ref{fig:qual_s1} and at ranks seven through ten in Figure~\ref{fig:qual_s3}.

The correction is concentrated where the benchmark metrics are measured. In each case the request is resolved by assessing candidates against the reference and the modification jointly. Because the MLLM grades a group of candidates in one response, it can weigh candidates that satisfy different parts of the request against each other, which is what separates a complete composed match from a partial one.

\subsection{Multiple Annotated Targets}

CIRCO annotates every database image that satisfies a query and scores with $\mathrm{mAP@}k$, so a ranking that surfaces several valid targets is credited for all of them. Figure~\ref{fig:qual_s4} shows what that measures. The modification replaces a cat in a suitcase with two children, and three database images satisfy it. The query stage ranks them second, third, and sixth, so $\mathrm{AP@}5$ is $0.39$. The candidate stage grades all three almost identically and moves them into the top three positions, so $\mathrm{AP@}5$ becomes $1.00$. The candidate stage behaves no differently here. CIRCO's annotation is what credits all three promotions instead of one.

\subsection{A Closed Candidate Set}

GeneCIS poses the problem differently from the other three benchmarks, and the difference shifts the burden onto the candidate stage. Each query supplies its own closed set of 15 images, so the query stage cannot change which images are available and can only order them. Improving the query stage cannot enlarge what is there to retrieve, which is why Table~\ref{tab:ksweep} shows GeneCIS unaffected by the number of pooled target descriptions while the three open-database benchmarks all gain from it.

Figure~\ref{fig:qual_s5} shows a focus-attribute query. The condition names only the attribute to compare, color, and not the object to retrieve. The reference is a pink child's shoe and one candidate is pink. The query stage ranks that candidate sixth, with five other shoes above it: matching the reference on object category is easy, and query-stage similarity does not isolate the single attribute the condition names. The candidate stage assesses each candidate against the reference and the condition together and moves the pink shoe to rank one.

The same thing separates the target in all five figures: not global visual similarity, which the query stage already captures, but one specific requirement that the reference and the modification define jointly. Grading candidates in small groups against both is what recovers it.

%% file: references.bib
@inproceedings{clip,
  title     = {Learning Transferable Visual Models From Natural Language Supervision},
  author    = {Radford, Alec and Kim, Jong Wook and Hallacy, Chris and Ramesh, Aditya and Goh, Gabriel and Agarwal, Sandhini and Sastry, Girish and Askell, Amanda and Mishkin, Pamela and Clark, Jack and Krueger, Gretchen and Sutskever, Ilya},
  booktitle = {Proceedings of the International Conference on Machine Learning (ICML)},
  pages     = {8748--8763},
  year      = {2021}
}

@inproceedings{osrcir,
  title     = {Reason-before-Retrieve: One-Stage Reflective Chain-of-Thoughts for Training-Free Zero-Shot Composed Image Retrieval},
  author    = {Tang, Yuanmin and Zhang, Jue and Qin, Xiaoting and Yu, Jing and Gou, Gaopeng and Xiong, Gang and Lin, Qingwei and Rajmohan, Saravan and Zhang, Dongmei and Wu, Qi},
  booktitle = {Proceedings of the IEEE/CVF Conference on Computer Vision and Pattern Recognition (CVPR)},
  pages     = {14400--14410},
  year      = {2025}
}

@article{thompson1933,
  title   = {On the Likelihood that One Unknown Probability Exceeds Another in View of the Evidence of Two Samples},
  author  = {Thompson, William R.},
  journal = {Biometrika},
  volume  = {25},
  number  = {3--4},
  pages   = {285--294},
  year    = {1933}
}

@inproceedings{russo2016,
  title     = {Simple Bayesian Algorithms for Best Arm Identification},
  author    = {Russo, Daniel},
  booktitle = {Proceedings of the Conference on Learning Theory (COLT)},
  pages     = {1417--1418},
  year      = {2016}
}

@inproceedings{cirr,
  title     = {Image Retrieval on Real-life Images with Pre-trained Vision-and-Language Models},
  author    = {Liu, Zheyuan and Rodriguez-Opazo, Cristian and Teney, Damien and Gould, Stephen},
  booktitle = {Proceedings of the IEEE/CVF International Conference on Computer Vision (ICCV)},
  pages     = {2125--2134},
  year      = {2021}
}

@inproceedings{tirg,
  title     = {Composing Text and Image for Image Retrieval - An Empirical Odyssey},
  author    = {Vo, Nam and Jiang, Lu and Sun, Chen and Murphy, Kevin and Li, Li-Jia and Fei-Fei, Li and Hays, James},
  booktitle = {Proceedings of the IEEE/CVF Conference on Computer Vision and Pattern Recognition (CVPR)},
  year      = {2019}
}

@inproceedings{artemis,
  title     = {{ARTEMIS}: Attention-based Retrieval with Text-Explicit Matching and Implicit Similarity},
  author    = {Delmas, Ginger and Rezende, Rafael S. and Csurka, Gabriela and Larlus, Diane},
  booktitle = {International Conference on Learning Representations (ICLR)},
  year      = {2022}
}

@inproceedings{clip4cir,
  title     = {Conditioned and Composed Image Retrieval Combining and Partially Fine-Tuning {CLIP}-Based Features},
  author    = {Baldrati, Alberto and Bertini, Marco and Uricchio, Tiberio and Del Bimbo, Alberto},
  booktitle = {Proceedings of the IEEE/CVF Conference on Computer Vision and Pattern Recognition Workshops (CVPRW)},
  year      = {2022}
}

@inproceedings{searle_circo,
  title     = {Zero-Shot Composed Image Retrieval with Textual Inversion},
  author    = {Baldrati, Alberto and Agnolucci, Lorenzo and Bertini, Marco and Del Bimbo, Alberto},
  booktitle = {Proceedings of the IEEE/CVF International Conference on Computer Vision (ICCV)},
  pages     = {15338--15347},
  year      = {2023}
}

@inproceedings{fashioniq,
  title     = {{Fashion IQ}: A New Dataset Towards Retrieving Images by Natural Language Feedback},
  author    = {Wu, Hui and Gao, Yupeng and Guo, Xiaoxiao and Al-Halah, Ziad and Rennie, Steven and Grauman, Kristen and Feris, Rogerio},
  booktitle = {Proceedings of the IEEE/CVF Conference on Computer Vision and Pattern Recognition (CVPR)},
  pages     = {11307--11317},
  year      = {2021}
}

@inproceedings{genecis,
  title     = {{GeneCIS}: A Benchmark for General Conditional Image Similarity},
  author    = {Vaze, Sagar and Carion, Nicolas and Misra, Ishan},
  booktitle = {Proceedings of the IEEE/CVF Conference on Computer Vision and Pattern Recognition (CVPR)},
  pages     = {6862--6872},
  year      = {2023}
}

@inproceedings{openclip,
  title     = {Reproducible Scaling Laws for Contrastive Language-Image Learning},
  author    = {Cherti, Mehdi and Beaumont, Romain and Wightman, Ross and Wortsman, Mitchell and Ilharco, Gabriel and Gordon, Cade and Schuhmann, Christoph and Schmidt, Ludwig and Jitsev, Jenia},
  booktitle = {Proceedings of the IEEE/CVF Conference on Computer Vision and Pattern Recognition (CVPR)},
  pages     = {2818--2829},
  year      = {2023}
}

@article{qwen3vl,
  title   = {{Qwen3-VL} Technical Report},
  author  = {Bai, Shuai and Cai, Yuxuan and Chen, Ruizhe and others},
  journal = {arXiv preprint arXiv:2511.21631},
  year    = {2025}
}

@inproceedings{pic2word,
  title     = {{Pic2Word}: Mapping Pictures to Words for Zero-shot Composed Image Retrieval},
  author    = {Saito, Kuniaki and Sohn, Kihyuk and Zhang, Xiang and Li, Chun-Liang and Lee, Chen-Yu and Saenko, Kate and Pfister, Tomas},
  booktitle = {Proceedings of the IEEE/CVF Conference on Computer Vision and Pattern Recognition (CVPR)},
  pages     = {19305--19314},
  year      = {2023}
}

@inproceedings{lincir,
  title     = {Language-only Efficient Training of Zero-shot Composed Image Retrieval},
  author    = {Gu, Geonmo and Chun, Sanghyuk and Kim, Wonjae and Kang, Yoohoon and Yun, Sangdoo},
  booktitle = {Proceedings of the IEEE/CVF Conference on Computer Vision and Pattern Recognition (CVPR)},
  pages     = {13225--13234},
  year      = {2024}
}

@inproceedings{contexti2w,
  title     = {{Context-I2W}: Mapping Images to Context-dependent Words for Accurate Zero-Shot Composed Image Retrieval},
  author    = {Tang, Yuanmin and Yu, Jing and Gai, Keke and Zhuang, Jiamin and Xiong, Gang and Hu, Yue and Wu, Qi},
  booktitle = {Proceedings of the AAAI Conference on Artificial Intelligence (AAAI)},
  pages     = {5180--5188},
  year      = {2024}
}

@inproceedings{predicir,
  title     = {Missing Target-Relevant Information Prediction with World Model for Accurate Zero-Shot Composed Image Retrieval},
  author    = {Tang, Yuanmin and Yu, Jing and Gai, Keke and Zhuang, Jiamin and Xiong, Gang and Gou, Gaopeng and Wu, Qi},
  booktitle = {Proceedings of the IEEE/CVF Conference on Computer Vision and Pattern Recognition (CVPR)},
  pages     = {24785--24795},
  year      = {2025}
}

@inproceedings{cirevl,
  title     = {Vision-by-Language for Training-Free Compositional Image Retrieval},
  author    = {Karthik, Shyamgopal and Roth, Karsten and Mancini, Massimiliano and Akata, Zeynep},
  booktitle = {Proceedings of the International Conference on Learning Representations (ICLR)},
  year      = {2024}
}

@inproceedings{ldre,
  title     = {{LDRE}: {LLM}-based Divergent Reasoning and Ensemble for Zero-Shot Composed Image Retrieval},
  author    = {Yang, Zhenyu and Xue, Dizhan and Qian, Shengsheng and Dong, Weiming and Xu, Changsheng},
  booktitle = {Proceedings of the International ACM SIGIR Conference on Research and Development in Information Retrieval (SIGIR)},
  pages     = {80--90},
  year      = {2024}
}

@inproceedings{seize,
  title     = {Semantic Editing Increment Benefits Zero-Shot Composed Image Retrieval},
  author    = {Yang, Zhenyu and Qian, Shengsheng and Xue, Dizhan and Wu, Jiahong and Yang, Fan and Dong, Weiming and Xu, Changsheng},
  booktitle = {Proceedings of the ACM International Conference on Multimedia (ACM MM)},
  pages     = {1245--1254},
  year      = {2024}
}

@inproceedings{ipcir,
  title     = {Imagine and Seek: Improving Composed Image Retrieval with an Imagined Proxy},
  author    = {Li, You and Ma, Fan and Yang, Yi},
  booktitle = {Proceedings of the IEEE/CVF Conference on Computer Vision and Pattern Recognition (CVPR)},
  pages     = {3984--3993},
  year      = {2025}
}

@inproceedings{cotmr,
  title     = {{CoTMR}: Chain-of-Thought Multi-Scale Reasoning for Training-Free Zero-Shot Composed Image Retrieval},
  author    = {Sun, Zelong and Jing, Dong and Lu, Zhiwu},
  booktitle = {Proceedings of the IEEE/CVF International Conference on Computer Vision (ICCV)},
  pages     = {22675--22684},
  year      = {2025}
}

@inproceedings{autocir,
  title     = {Generative Thinking, Corrective Action: User-Friendly Composed Image Retrieval via Automatic Multi-Agent Collaboration},
  author    = {Cheng, Zhangtao and Ma, Yuhao and Lang, Jian and Zhang, Kunpeng and Zhong, Ting and Wang, Yong and Zhou, Fan},
  booktitle = {Proceedings of the ACM SIGKDD Conference on Knowledge Discovery and Data Mining (KDD)},
  pages     = {334--344},
  year      = {2025}
}

@inproceedings{gmixer,
  title     = {{G-MIXER}: Geodesic Mixup-based Implicit Semantic Expansion and Explicit Semantic Re-ranking for Zero-Shot Composed Image Retrieval},
  author    = {Lim, Jiyoung and Yang, Heejae and Lee, Jee-Hyong},
  booktitle = {Proceedings of the IEEE/CVF Conference on Computer Vision and Pattern Recognition (CVPR)},
  pages     = {33891--33900},
  year      = {2026}
}

@inproceedings{stitch,
  title     = {{STiTch}: Semantic Transition and Transportation in Collaboration for Training-Free Zero-Shot Composed Image Retrieval},
  author    = {Li, Miaoge and Wang, Dongsheng and Sun, Zening and Zhang, Jinsen and Luo, Wenhan and Guo, Jingcai},
  booktitle = {Proceedings of the IEEE/CVF Conference on Computer Vision and Pattern Recognition (CVPR)},
  pages     = {12374--12384},
  year      = {2026}
}

@inproceedings{wiser,
  title     = {{WISER}: Wider Search, Deeper Thinking, and Adaptive Fusion for Training-Free Zero-Shot Composed Image Retrieval},
  author    = {Wang, Tianyue and Qu, Leigang and Yang, Tianyu and Hao, Xiangzhao and Xu, Yifan and Guo, Haiyun and Wang, Jinqiao},
  booktitle = {Proceedings of the IEEE/CVF Conference on Computer Vision and Pattern Recognition (CVPR)},
  pages     = {16865--16875},
  year      = {2026}
}

@inproceedings{llm_judge,
  title     = {Judging {LLM}-as-a-Judge with {MT}-Bench and Chatbot Arena},
  author    = {Zheng, Lianmin and Chiang, Wei-Lin and Sheng, Ying and Zhuang, Siyuan and Wu, Zhanghao and Zhuang, Yonghao and Lin, Zi and Li, Zhuohan and Li, Dacheng and Xing, Eric P. and Zhang, Hao and Gonzalez, Joseph E. and Stoica, Ion},
  booktitle = {Advances in Neural Information Processing Systems (NeurIPS)},
  year      = {2023}
}

@inproceedings{unfair_eval,
  title     = {Large Language Models are not Fair Evaluators},
  author    = {Wang, Peiyi and Li, Lei and Chen, Liang and Cai, Zefan and Zhu, Dawei and Lin, Binghuai and Cao, Yunbo and Kong, Lingpeng and Liu, Qi and Liu, Tianyu and Sui, Zhifang},
  booktitle = {Proceedings of the 62nd Annual Meeting of the Association for Computational Linguistics (Volume 1: Long Papers)},
  pages     = {9440--9450},
  year      = {2024},
  doi       = {10.18653/v1/2024.acl-long.511}
}

@inproceedings{optionorder,
  title     = {Large Language Models Sensitivity to the Order of Options in Multiple-Choice Questions},
  author    = {Pezeshkpour, Pouya and Hruschka, Estevam},
  booktitle = {Findings of the Association for Computational Linguistics: NAACL 2024},
  pages     = {2006--2017},
  year      = {2024},
  doi       = {10.18653/v1/2024.findings-naacl.130}
}

@inproceedings{selfconsistency,
  title     = {Self-Consistency Improves Chain of Thought Reasoning in Language Models},
  author    = {Wang, Xuezhi and Wei, Jason and Schuurmans, Dale and Le, Quoc V. and Chi, Ed H. and Narang, Sharan and Chowdhery, Aakanksha and Zhou, Denny},
  booktitle = {International Conference on Learning Representations (ICLR)},
  year      = {2023}
}
